\documentclass[runningheads]{llncs}
\usepackage{color}
\usepackage{array}
\usepackage{amsmath}
\usepackage{makecell} 
\usepackage{placeins}
\usepackage{graphicx}
\usepackage{multirow}
\usepackage{algorithm}
\usepackage[T1]{fontenc}
\usepackage{algpseudocode}
\usepackage[dvipsnames]{xcolor}
\usepackage{eso-pic}
\usepackage{xcolor}
\usepackage{hyperref}
\hypersetup{hidelinks}
\AddToShipoutPictureFG*{%
  \AtPageUpperLeft{%
    \put(0,\LenToUnit{-1.80cm}){%
      \makebox[\paperwidth][c]{%
        \begin{minipage}[t]{0.70\paperwidth}
          \centering\scriptsize\color{black!75}
          \textit{This is the author's accepted manuscript of the paper published in Advances in Computational Collective Intelligence (ICCCI 2025), Communications in Computer and Information Science, vol.~2747, pp.~107--121, Springer, 2026. Published version: \url{https://doi.org/10.1007/978-3-032-10202-7_8}}
        \end{minipage}%
      }%
    }%
  }%
  \AtPageLowerLeft{%
    \put(0,\LenToUnit{1.20cm}){%
      \makebox[\paperwidth][c]{%
        \begin{minipage}[b]{0.70\paperwidth}
          \centering\fontsize{6.5pt}{8pt}\selectfont\color{black!75}
          \textit{\copyright~2026 The Author(s), under exclusive license to Springer Nature Switzerland AG. This version of the proceeding paper has been accepted for publication, after peer review (when applicable) and is subject to Springer Nature's AM terms of use (\url{https://www.springernature.com/gp/open-research/policies/accepted-manuscript-terms}), but is not the Version of Record and does not reflect post-acceptance improvements, or any corrections. The Version of Record is available online at: \url{https://doi.org/10.1007/978-3-032-10202-7_8}}
        \end{minipage}%
      }%
    }%
  }%
}

\begin{document}
\title{Performance Analysis and Optimization for a Multi-tasking Federated Learning Framework}

\titlerunning{Multi-tasking Federated Learning's Optimization}
%
\author{Xuan-Phuc Phan-Nguyen\inst{1}\orcidID{0000-0002-8817-7411} \and 
Phu-Quoc Pham \inst{1}\orcidID{ 0009-0003-0937-8210} \and
Thao Nguyen-Thi-Thanh \inst{1}\orcidID{0009-0002-3629-1519} \and
Nga Ly-Tu\inst{1,2}\orcidID{0000-0003-4052-3052} 
}
\authorrunning{Xuan-Phuc et al.}
%
\institute{
    International University, Ho Chi Minh City, Vietnam \\
    \and
    Vietnam National University, Ho Chi Minh City, Vietnam \\
    \email{pnxuanphuc.work@gmail.com, ppquoc23@gmail.com, thanhthao0211nguyen@gmail.com, ltnga@hcmiu.edu.vn
    }
}
\maketitle              
\begin{abstract}
Federated learning (FL) has been growing rapidly in recent years, thanks to its advantages in enhancing privacy and security while maintaining high accuracy. However, challenges such as overfitting, adaptive optimization, client heterogeneity, and communication efficiency impact real-world performance. Hence, optimizations for both the server and its clients play an important role in federated learning. This paper suggests FedSAP, a federated learning framework for training multiple models at once. To improve generalization and model convergence, we leverage enhancements such as warm-up rounds, pseudo-gradient, class weighting, and adaptive learning rates with dual cosine decay. Specifically, we conducted one simulated and two distributed experiments covering 7 optimizers, namely FedAvg, FedProx, SCAFFOLD, FedAvgM, FedOpt, FedAdam, and FjORD over $3$ different datasets, including our RSSITag, VGG-Face2, and FERPlus, on various edge devices, from high-computing-power devices like RTX $3090$ Ti, $4060$ and $4070$ to resource-constrained devices such as Jetson Orin Nano and Jetson Nano. Then, we present general criteria for non-IID data partitioning. Finally, our simulated results on the CIFAR-10 dataset achieve a $1.55\%$ to $7.54\%$ improvement in accuracy compared to the traditional FL framework.


\end{abstract}
\section{Introduction}
Federated learning (FL), a paradigm first introduced by Google in 2016 \cite{mammen2021federated}, has emerged as a promising approach to train collaborative models on multiple devices without sharing sensitive local data. Recognizing the significance of this technology, researchers and those interested in distributed model training have designed federated learning frameworks. Flower AI is known to be easy to use and compatible with other systems \cite{beutel2022flower}. NVFlare from NVIDIA has a security-hardened architecture and governance \cite{githubGitHubNVIDIANVFlare}. TensorFlow Federated (TFF) works well with the TensorFlow ecosystem \cite{githubGitHubGoogleparfaittensorflowfederated}, and Federated AI Technology Enabler (FATE) is used in industry \cite{githubGitHubFederatedAIFATE}. Following this path, many federated learning algorithms have been created, including common weight averaging methods like FedAvg \cite{mcmahan2017communication}, FedProx \cite{li2021federated}, and SCAFFOLD \cite{karimireddy2020scaffold}, as well as momentum-based and adaptive methods like FedAvgM \cite{hsu2019measuring}, FedOpt \cite{reddi2020adaptive}, FedAdam \cite{reddi2020adaptive}, and FjORD \cite{horvath2021fjord}.

Furthermore, our previous work demonstrated some related aspects of distributed communications by securely transmitting pre-trained face detection models over the internet to up to ten low-power edge devices, such as Jetson Nano, via $4$ protocols such as TCP-based, FTPS, MQTT, and gRPC. We found that gRPC had the best CPU and disk efficiency for long-term use \cite{Nga2025Op}. We obtained our RSSITag dataset from a previous study and used the Convolutional Neural Network (CNN) and its lighter version (LiCNN) to sort the group tags on this dataset. The results allowed us to change the power more efficiently to increase the group tag classification rate of our UHF-RFID \cite{thao2024ML}. 

Most recently, our curiosity about solving fluctuation issues during clients' local weight updates and enhancing model performance through flexible learning rates and mathematical optimizations has grown significantly. Hence, our contributions in this paper:
\begin{itemize}
    \item \textit{Firstly}, we address these clients' weight update oscillations by implementing a federated learning framework to support attendance systems in multi-tasking contexts called FedSAP that utilizes adaptive learning rates to stabilize training and improve model performance across diverse client environments in Sec. \ref{sec:methodology}. Specifically, we integrate 5 mathematical optimizations that enhance convergence and generalization, particularly in the context of client heterogeneity (Eq. \ref{eq:pseudo_gradient} - \ref{eq:adaptive_lr}), demonstrating performance improvements over the Flower AI framework on 7 FL methods in a simulated environment, shown in Table \ref{tab:compare_with_flower_ai}.
    \item \textit{Secondly}, we propose criteria for non-IID data (Eq. \ref{eq:criteria_noniid} - \ref{eq:criteria_fer}), an algorithm for 6 multi-task federated learning methods (Alg. \ref{alg:multitask_fl}), and the experimental implementations support two-layer attendance systems with face and RFID tag identifications and track students' in-class behaviors through tag IDs and facial emotions. Specifically, we used our RSSITag dataset \cite{thao2024ML} for both scenarios and additional VGG-Face2 \cite{kaggleVGGFace2} and FERPlus \cite{barsoum2016training} for scenario $1$ and $2$, respectively. 
\end{itemize}

\section{Literature Review}
\label{sec:literature_review}
Federated learning (FL) has rapidly evolved as a privacy-preserving distributed machine learning paradigm, enabling collaborative model training across decentralized data silos without direct data sharing \cite{Wen2022}. This approach is particularly advantageous in domains with stringent privacy requirements, such as healthcare, finance, and edge computing \cite{Yurdem2024}. The foundational FedAvg algorithm and its successors have established the core methodology for aggregating local model updates while addressing issues of communication efficiency and statistical heterogeneity \cite{Qi2024}.

\subsection{Strengths of Existing Methods}
The principal strengths of FL frameworks lie in their ability to maintain data privacy, reduce communication overhead, and scale across heterogeneous devices \cite{Yurdem2024}. One of the most modern FL frameworks like Flower AI further streamlined deployment and integration, supporting a wide range of applications and hardware environments \cite{Aledhari2020}. Recent advances in aggregation techniques, such as momentum-based like FedAvgM and adaptive optimizers, such as FedAdam and FedOpt, have improved convergence rates and robustness to non-IID data distributions \cite{Qi2024}. Additionally, regularization strategies and client-side adaptations, namely FedProx and SCAFFOLD, have been proposed to mitigate the adverse effects of client heterogeneity and unreliable updates \cite{Shanmugarasa2023}. A more recent method, called FjORD, also demonstrated its capability to address fairness, overcome client heterogeneity, and improve accuracy with the ordered dropout technique. \cite{horvath2021fjord}. 

\subsection{Research Gap}
Despite these advances, several persistent challenges remain. Overfitting and poor generalization can occur, especially under highly non-IID data distributions or when client participation is sporadic \cite{Mohammadi2024}. Adaptive optimization methods, while effective, often require careful tuning and may not fully address oscillations in local updates or the instability introduced by heterogeneous client resources \cite{Shanmugarasa2023}. Communication efficiency, particularly in resource-constrained edge environments, continues to be a bottleneck, with trade-offs between update frequency, model accuracy, and network reliability \cite{Aledhari2020,Wen2022}. Furthermore, most existing frameworks focus on single-task learning, lacking systematic support for multi-task federated learning scenarios where multiple objectives or models must be trained concurrently.

\subsection{Motivation for this Work}
Recent literature highlights the need for more flexible and robust optimization strategies that can adapt to both the server and client dynamics, especially in multi-task settings. Techniques such as warm-up rounds, pseudo-gradient corrections (Eq. \ref{eq:pseudo_gradient}), class weighting (Eq. \ref{eq:weighted_loss}), and adaptive learning rate schedules (Eq. \ref{eq:linear_decay}, \ref{eq:dual_cosine}, and \ref{eq:adaptive_lr}) have shown promise in improving convergence and generalization in deep learning contexts but are not yet widely integrated or systematically evaluated across diverse FL algorithms and hardware. Moreover, there is a lack of standardized criteria for non-IID data partitioning, which we propose in Eq. \ref{eq:criteria_noniid} - \ref{eq:criteria_fer}. This is critical for benchmarking and comparison of FL methods in real-world deployments. Most importantly, we want to resolve two objectives for multi-tasking FL and three for non-IID criteria, which highly motivates us to build the FedSAP framework (Fig. \ref{fig:proposed_framework}).

\section{Methodology}
\label{sec:methodology}

\begin{figure}[H]
    \centering
    \includegraphics[width=1.0\textwidth]{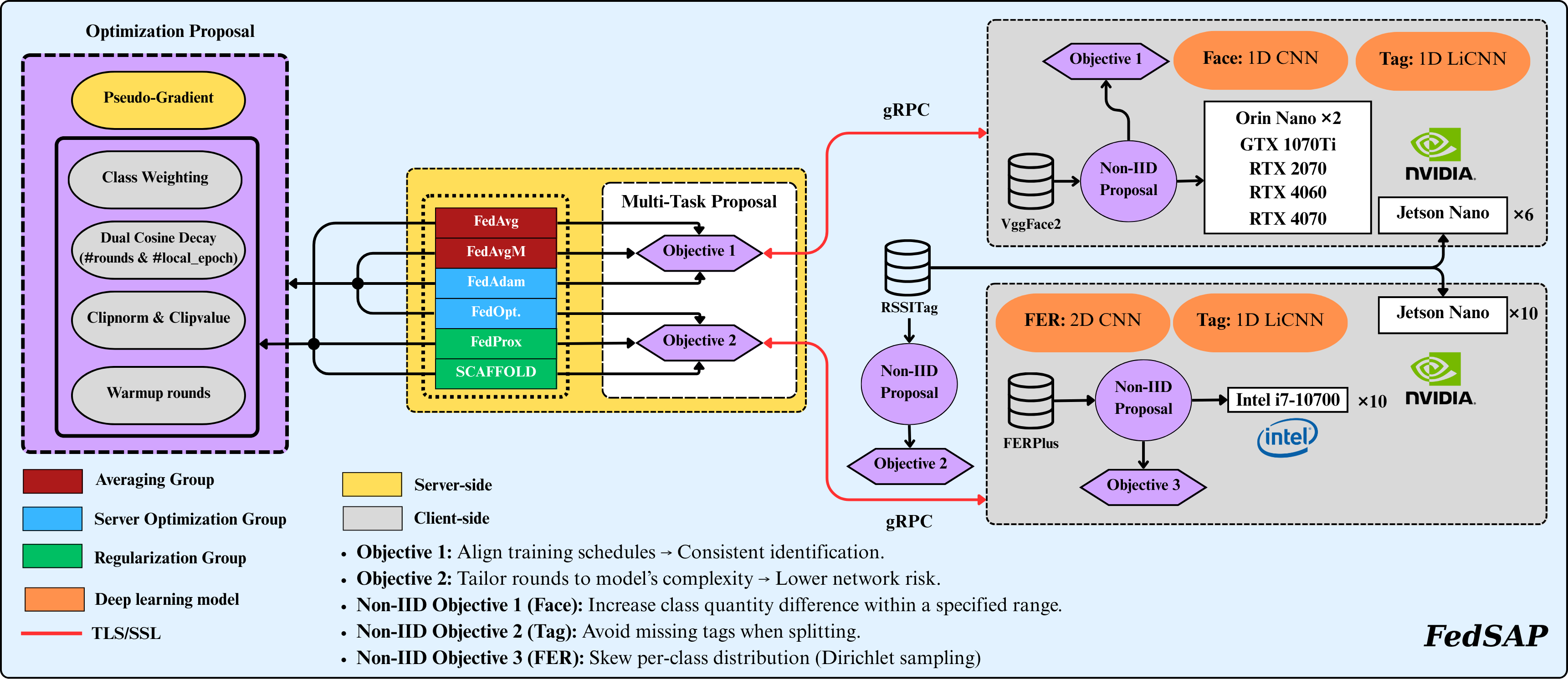}
    \caption{FedSAP: Our proposed multi-tasking federated learning framework}
    \label{fig:proposed_framework}
\end{figure}

To address the challenges mentioned in Sec. \ref{sec:literature_review}, our proposed multi-tasking federated learning framework, illustrated in Fig. \ref{fig:proposed_framework}, introduces several integrated optimization strategies (highlighted in purple) to address the inherent challenges of heterogeneous data distribution and diverse task objectives in federated environments. In particular, our framework's core innovation lies in its dual-objective architecture, which simultaneously addresses training consistency and model complexity adaptation. 

To begin with, we implement and integrate five key components on the optimization aspect: \textit{pseudo-gradient} on the server for handling gradient estimation under communication constraints, \textit{class weighting} to mitigate class imbalance across clients, \textit{dual cosine decay} that schedules models' learning rate using both communication rounds and local epochs, \textit{clipnorm/clipvalue} for gradient stability, and \textit{warmup rounds} for smoother convergence initialization. 

Then, these optimizations work strategically with our non-IID proposals, which dynamically adapt to three distinct data heterogeneity scenarios: increasing class quantity differences within specified ranges (Face), preventing tag loss during data splitting (Tag), and managing skewed per-class distributions through Dirichlet sampling (FER). FedSAP leverages gRPC with TLS encryption for efficient client-server communication and supports 6 federated algorithms, namely FedAvg, FedAvgM, FedAdam, FedOpt, FedProx, and SCAFFOLD, while being validated across VggFace2, RSSITag, and FERPlus datasets and heterogeneous hardware configurations, demonstrating its practical applicability in real-world multi-task FL scenarios. Beyond our previous work \cite{thao2024ML}, here we adapted CNN-based models and their lightweight variants (LiCNN) to all three tasks. 

To implement the real-world phase, our FedSAP proposal and FL algorithms apply and deploy all real devices for two multitasking scenarios: (i) two layers of attendance checking based on target face recognition and RFID group tag classification in Sec. \ref{sec:scenario1}, and (ii) student's emotional behavior tracking, which targets facial emotion recognition (FER) and RFID group tag classification in Sec. \ref{sec:scenario2}. In scenario $1$, the VGG-Face2 dataset \cite{kaggleVGGFace2} is applied for face recognition tested with $6$ different clients with $8$GB GPUs, including $2$ Jetson Orin Nanos, $2$ PCs (GTX 1070Ti and RTX $2070$), and $2$ laptops with RTX $4060$ and RTX $4070$. Currently, the framework integrates an RFID group tag classification system running on Jetson Nanos $6$. In scenario $2$, the FERPlus dataset \cite{barsoum2016training} is applied for facial emotion recognition tested with $10$ clients, each of which is an Intel Core i$7$-$10700$ PC with $8$GB RAM, while integrating RFID group tag classification on $10$ Jetson Nanos. Our RSSITag was used for both experimental scenarios \cite{thao2024ML}.

\subsection{Proposed Federated Learning Optimizations}
Starting with the left side of our framework (Fig. \ref{fig:proposed_framework}), we typically implement several FL optimizers with adaptations on the server's side that partially maintain their core principles while fitting them into a weight-aggregation paradigm. We thereby estimate the gradient through pseudo-approximation for each layer (Eq. \ref{eq:pseudo_gradient}) in adaptive methods such as FedAvgM, FedOpt, and FedAdam to preserve simplicity on the client's side while granting the server enhanced control over the updates and maintain consistency. Specifically, let's $\Delta_t$ be our pseudo-gradient, which is derived as follows:
\begin{equation}
    \Delta_t = \sum_{k=1}^{K} \frac{n_k}{n}(w^k_t - w_t)
    \label{eq:pseudo_gradient}
\end{equation}
In addition, we also implemented several optimizations for local clients. These optimizations tackle prevalent challenges in FL environments and are applicable to all server-side optimizers. Overfitting avoidance mechanisms include warming rounds with high initial learning rates and linear decay as follows:
\begin{equation}
    \eta_t = \eta_{init} \cdot \alpha^t
    \label{eq:linear_decay}
\end{equation}
where $\alpha$, the scaling factor with the power of round $t$, which is used during the first few rounds. This is supplemented by gradient clipping as 
\begin{equation}
    \nabla w_{clipped} = \frac{\nabla w}{\max(1, \|\nabla w\| / clipnorm)}
    \label{eq:grad_clip}
\end{equation}
in which clipnorm is clipping threshold and L2 regularization as
\begin{equation}
    \mathcal{L}_{reg} = \mathcal{L} + \lambda \|w\|^2
    \label{eq:l2_reg}
\end{equation}
where $\mathcal{L}$ is loss function, and $\lambda \|w\|^2$ is L2 or squared Euclidean norm of the weight.

We also proposal and implement weighted classes to balance precision and recall as follows 
\begin{equation}
    \mathcal{L}_{weighted} = \sum_i w_i \cdot \mathcal{L}_i
    \label{eq:weighted_loss}
\end{equation}

For adaptive learning rate strategy, we employ a sophisticated dual cosine decay mechanism for both local weight updates and the client's deep learning rate as
\begin{equation}
    \eta_{client} = \eta_{min} + (\eta_{init} - \eta_{min}) \cdot [0.5 \cdot (1 + \cos(\frac{\pi \cdot t}{T})) \cdot 0.5 \cdot (1 + \cos(\frac{\pi \cdot e}{E}))]
    \label{eq:dual_cosine}
\end{equation}
in which $T$ represents the total communication rounds, $t$ is the current round, $E$ is the total epochs, and $e$ is the current epoch. Generally, this approach allows for fine-grained adaptation to both global and local training progress since it provides a smoother reduction for more stable convergence compared to factor decay during the warm-up state. Partial weight updates represent a feature not present in the original algorithms as
\begin{equation}
    w_{t+1} = w_t + \eta_{adaptive} \cdot (w_{global} - w_t)
    \label{eq:partial_update}
\end{equation}
where the adaptive learning rate is calculated using cosine decay as
\begin{equation}
    \eta_{adaptive} = \eta_{min} + \eta_{init} \cdot 0.5 \cdot (1 + \cos(\frac{\pi \cdot t}{T}))
    \label{eq:adaptive_lr}
\end{equation}

\subsection{Proposed Criteria for Non-IID Data}
Next, on the right side of Fig. \ref{fig:proposed_framework}, let us define general criteria to generate non-IID datasets in Eq. \ref{eq:criteria_noniid} based on the three datasets VGG-Face2 \cite{kaggleVGGFace2}, our RSSITag \cite{thao2024ML}, and FERPlus \cite{barsoum2016training}.
\begin{equation}    
    \mathcal{P}_i = \left( \frac{\mathcal{C}_i \times \mathcal{T}_i}{\mathcal{V}_i} \right) \oplus \left( \sum_{k=1}^{n} \mathcal{R}_k \right) \otimes \mathcal{D}
    \label{eq:criteria_noniid}
\end{equation}
where \( \mathcal{P}_i \) is partition \( i \) of the dataset (non-IID split) and \( \mathcal{C}_i \) is class distribution for client \( i \) (Face Recognition):
\begin{equation}
    \mathcal{C}_i = \texttt{random\_subset}(\mathcal{C}, \texttt{min\_classes}, \texttt{max\_classes})
    \label{eq:criteria_face}
\end{equation}
\( \mathcal{T}_i \) is label range partitioning for client \( i \) (RSSITag):
\begin{equation}
    \mathcal{T}_i = \texttt{select\_labels}(\mathcal{T}, \mathcal{R}_1, \mathcal{R}_2, \mathcal{R}_3, \mathcal{R}_4,...,\mathcal{R}_n)
    \label{eq:criteria_tag}
\end{equation}
\( \mathcal{V}_i \) is fixed test and validation sizes for partition \( i \) (Facial Emotion Recognition):
\begin{equation}
    \mathcal{V}_i = \texttt{split\_dataset}(\mathcal{D}, \texttt{test\_size}, \texttt{val\_size})
    \label{eq:criteria_fer}
\end{equation}
\( \oplus \) is combination operator ensures non-IID distribution by combining the class distribution and the label ranges, \( \otimes \) is the partitioning operator such that the data set is split into partitions with fixed test size and \( \sum_{k=1}^{n} \mathcal{R}_k \) is the sum of all predefined label ranges covering all ranges. 

To illustrate our non-IID formulation, consider a federated 2-layer smart attendance system deployed across educational institutions, including facial recognition with RFID tags for attendance verification or in-class student behavior analysis through continuous group tag classification and facial expression monitoring. The following (Eq.~\ref{eq:criteria_noniid}): $\mathcal{C}_i$ varies significantly as elementary schools track 200-500 identities while universities manage 5,000-20,000 (Eq.~\ref{eq:criteria_face}); $\mathcal{T}_i$ preserves all RFID tag types across all institutions (e.g., 4 kinds of RFID tags for ours) through tag pre-selection and label range partitioning (Eq.~\ref{eq:criteria_tag}) \cite{thao2024ML}; and $\mathcal{V}_i$ addresses the skew of the emotion distribution where exam periods yield stress-dominated expressions at universities versus diverse emotional patterns at elementary schools (Eq.~\ref{eq:criteria_fer}). The combination operator $\oplus$ ensures that each institution maintains its unique class-tag relationships, while the partitioning operator $\otimes$ guarantees consistent validation sets despite heterogeneous client resources ranging from Jetson Nanos to RTX-powered servers.
\subsection{Proposed Multi-tasking Algorithm}

\begin{algorithm}[htbp]
    \caption{Multi-Task Federated Learning for Two Objectives}
    \label{alg:multitask_fl}
    \begin{algorithmic}[1]
        \State \textbf{Input:} Tasks $\mathcal{T} =$ \{Face, Tag, FER\}, Ports $\mathcal{P} = \{50051, 50052, 50053\}$.
        \State \textbf{Output:} Trained models $\mathcal{M}_1, \mathcal{M}_2$ for selected tasks
        
        \Procedure{MultiTaskFL}{$scenario, \alpha$} \Comment{$\alpha \in [0,1]$ balances objectives}
            \State $(t_1, t_2) \gets$ SelectTasks($\mathcal{T}, scenario$) \Comment{$t_1, t_2$: Two selected tasks in $\mathcal{T}$}
            \State $(p_1, p_2) \gets$ AssignPorts($t_1, t_2, \mathcal{P}$) \Comment{$p_1, p_2$: Two selected ports in $\mathcal{P}$}
            \State $opt \gets$ SelectFLOptimizer($scenario$) \Comment{$opt$: Selected FL optimizer}
            \State \Comment{Scenario 1: $opt \in \{$FedAvg, FedAvgM, FedAdam$\}$, $\alpha \approx 0.8$}
            \State \Comment{Scenario 2: $opt \in \{$FedOpt, FedProx, SCAFFOLD$\}$, $\alpha \approx 0.2$}
            
            \State $\mathcal{M}_1, \mathcal{M}_2 \gets$ LoadModels($t_1, t_2$) \Comment{$\mathcal{M}$: Selected deep learning model in \cite{Nga2025Op}}
            \State $r_1 \gets R_{base}$; $r_2 \gets$ AdaptiveRounds($\mathcal{M}_2$) \Comment{$\mathcal{R}_{base}$, $r$: Default \& assigned rounds}
            
            \While{not (HasCompleted($\mathcal{M}_1$) \textbf{and} HasCompleted($\mathcal{M}_2$))}
                \State \textbf{parallel for} $i \in \{1, 2\}$ \textbf{do} \Comment{i: Task's index}
                    \State \quad $gRPC_i \gets$ StartServer($p_i$)
                    
                    \If{$\alpha > 0.5$} \Comment{Objective 1 dominant}
                        \State \quad $\mathcal{M}_i \gets$ TrainAligned($\mathcal{M}_i, opt, r_i$)                 
                    \Else \Comment{Objective 2 dominant}
                        \State \quad $\mathcal{M}_i \gets$ TrainAdaptive($\mathcal{M}_i, opt, r_i$)
                        \State \quad $r_i \gets$ DualCosineDecay($r_i, \mathcal{M}_{i_{complexity}}$)
                    \EndIf
                    
                    \State \quad ApplyOptimizations(opt) \Comment{Equations \ref{eq:pseudo_gradient} - \ref{eq:adaptive_lr}}
                    \State \quad $\mathcal{M}_i \gets$ Aggregate($clients_i$, $opt$)
                \State \textbf{end parallel for}
                \State $\alpha \gets$ UpdateBalance($\mathcal{M}_{1_{loss}}$, $\mathcal{M}_{2_{loss}}$, $\alpha$) \Comment{Dynamic objective balancing}
            \EndWhile
            
            \State \textbf{return} $\mathcal{M}_1, \mathcal{M}_2$
        \EndProcedure
        
        \Function{AdaptiveRounds}{dl\_model}
            \State $complexity \gets$ CountParams(dl\_model) $/$ $10^6$
            \State \textbf{return} $\max(500, \min(50, complexity \times 10))$ 
        \EndFunction
        
        \Function{UpdateBalance}{$loss_1, loss_2, \alpha$}
            \State $\Delta \gets |loss_1 - loss_2| / \max(loss_1, loss_2)$
            \State \textbf{return} $\alpha + 0.1 \times \tanh(\Delta)$ \Comment{Smooth transition}
        \EndFunction
    \end{algorithmic}
\end{algorithm}

We conclude the framework with the middle part, where we implement \textbf{Algorithm \ref{alg:multitask_fl}} to orchestrate multi-task objectives through dynamic balancing; see Table \ref{alg:multitask_fl}. The algorithm selects two tasks from Face/Tag/FER, assigns them to separate gRPC ports, and applies federated optimizers based on the dominant objective. Methods such as FedAvg, FedAvgM, and FedAdam prioritize Objective 1 for consistent identification and a lower training time gap between 2 tasks, covering 12 edge devices at the time, while optimizers like FedOpt, FedProx, and SCAFFOLD emphasize Objective 2 for models' complexity-aware communication, covering up to 20 devices concurrently. The algorithm dynamically adjusts the objective balance $\alpha$ based on task performance, seamlessly integrating our optimization proposals (left) with heterogeneous client scenarios (right) through adaptive training orchestration.

\section{Implementation and Results: Simulation \& Two Real-world Scenarios}
\subsection{Performance of FlowerAI and FedSAP Proposal}
\begin{figure}[htbp]
    \centering
    \includegraphics[width=1.0\linewidth]{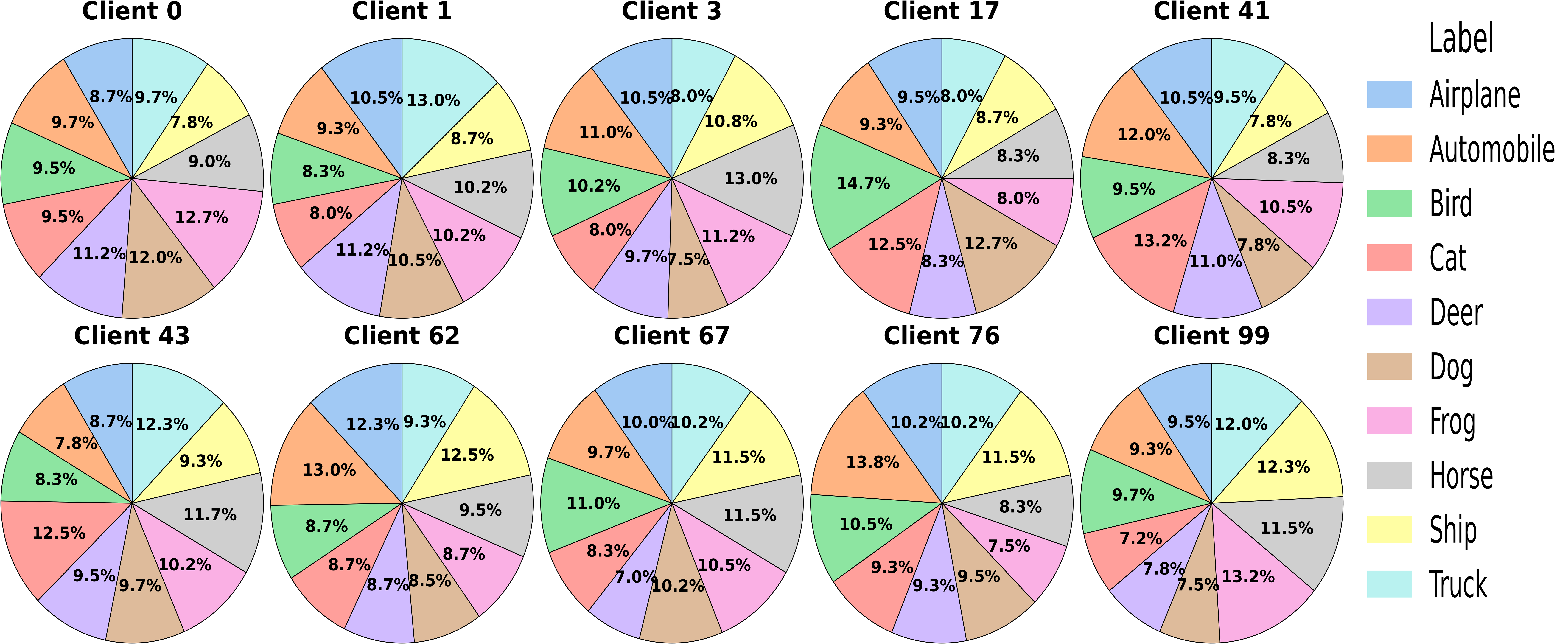}
    \caption{Distribution CIFAR-10 \cite{cifar-10} for Table \ref{tab:compare_with_flower_ai}} 
    \label{fig:cifar10_dashboard}
\end{figure}

In the simulation phase, we evaluated our framework compared to the Flower AI framework under seven FL algorithms. Particularly, we perform experiments on the CIFAR-10 dataset, consisting of $60,000$ images in $10$ classes, partitioned among $100$ clients, ensuring that each client receives a subset containing all labels to simulate decentralized learning. Some examples of their data distribution are illustrated in Fig. \ref{fig:cifar10_dashboard}.

Our strategy randomly selects $10$ clients from $100$ per round to simulate real-world availability constraints. Training runs for $500$ communication rounds, and each selected client performs one local epoch per round using a batch size of $32$. A CNN-based encoder serves as the backbone for all models \cite{thao2024ML}. We evaluated model performance using test accuracy (Acc.), precision (Prec.), recall (Rec.), and F1 score (F1), ensuring a comprehensive comparison against flower AI-based FL strategies.

\begin{table}[htbp]
    \centering
    \caption{Compare Flower AI and FedSAP  proposal based on CIFAR-10 dataset \cite{cifar-10}}
    \begin{tabular}{|l|c|c|c|c|c|c|c|c|}
        \hline
        \multirow{2}{*}{\textbf{Algorithms}} & \multicolumn{4}{c|}{\textbf{Flower AI 
 \cite{beutel2022flower}}} & \multicolumn{4}{c|}{\textbf{FedSAP Proposal}} \\
        \cline{2-9} 
        & Acc. & Prec. & Rec. & F1 & Acc. & Prec. & Rec. & F1 \\ 
        \hline
         FedAvg & 0.6351 & 0.6378 & 0.6351 & 0.6352 & \textbf{0.7029} & \textbf{0.7205} & \textbf{0.7028} & \textbf{0.7079} \\
        \hline
         FedAvgM & 0.5194 & 0.5292 & 0.5195 & 0.5081 & \textbf{0.5405} & \textbf{0.5497} & \textbf{0.5405} & \textbf{0.5416} \\
        \hline
         FedAdam & 0.6329 & 0.6381 & 0.6329 & 0.6325 & \textbf{0.6639} & \textbf{0.6744} & \textbf{0.6639} & \textbf{0.6660} \\
        \hline 
         FedOpt & 0.6298 & 0.6336 & 0.6298 & 0.6291 & \textbf{0.6453} & \textbf{0.6594} & \textbf{0.6453} & \textbf{0.6491} \\
        \hline
         SCAFFOLD & 0.6403 & 0.6375 & 0.6403 & 0.6364 & \textbf{0.7087} & \textbf{0.7266} & \textbf{0.7087} & \textbf{0.7135} \\
         \hline 
         FedProx & 0.6258 & 0.6262 & 0.6258 & 0.6253 & \textbf{0.7012} & \textbf{0.7224} & \textbf{0.7017} & \textbf{0.7074} \\
        \hline    
         FjORD & 0.6649 & 0.6602 & 0.6649 & 0.6596 & \textbf{0.7152} & \textbf{0.7383} & \textbf{0.7152} & \textbf{0.7216}
 \\
        \hline   
    \end{tabular}
    \label{tab:compare_with_flower_ai}
\end{table}

Table \ref{tab:compare_with_flower_ai} shows the performance metrics of our proposed and Flower AI using seven FL strategies such as FedAvg, FedAvgM, FedAdam, FedOpt, SCAFFOLD\footnotemark[1]\footnotetext[1]{We re-implement SCAFFOLD algorithm in Flower AI framework following the NVFlare-based variance reduction approach \cite{githubGitHubNVIDIANVFlare}}, FedProx and FjORD. Our FedSAP framework achieves an accuracy improvement ranging from $1.55\%$ (FedOpt) to $7.54\%$ (FedProx) for all methods. These results highlight the effectiveness of our framework in enhancing key FL strategies while maintaining stability across different optimization approaches.

\subsection{Scenario $1$: Attendance Check Based on Face and Tag Tasks} \label{sec:scenario1}
The VGG-Face2 data set is used for face recognition based on our proposed criteria for non-IID data (Eq. \ref{eq:criteria_noniid}), with FL distributed across six heterogeneous clients such as $2$ Jetson Orin Nanos, $2$ PCs, and $2$ laptops. 

\begin{figure}[htbp]
    \centering
    \includegraphics[width=0.48\textwidth]{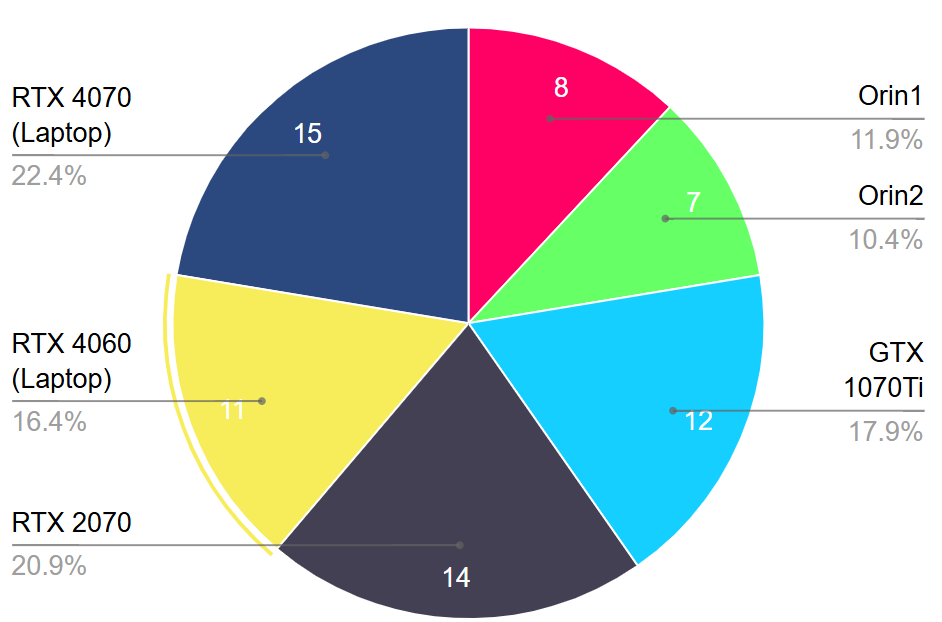}
    \includegraphics[width=0.51\textwidth]{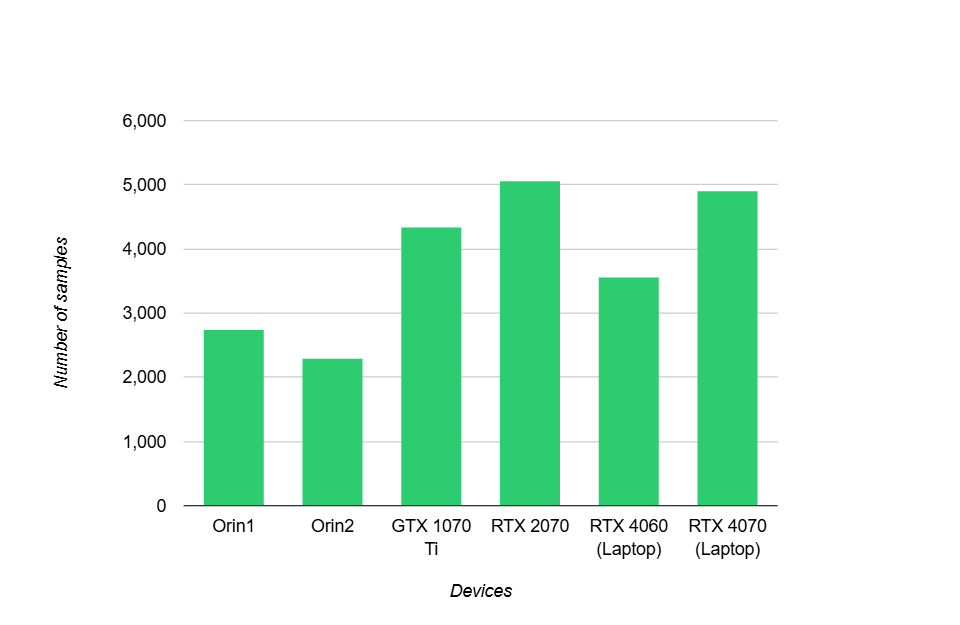}
    \par\vspace{0.5cm}
    \includegraphics[width=0.8\textwidth]{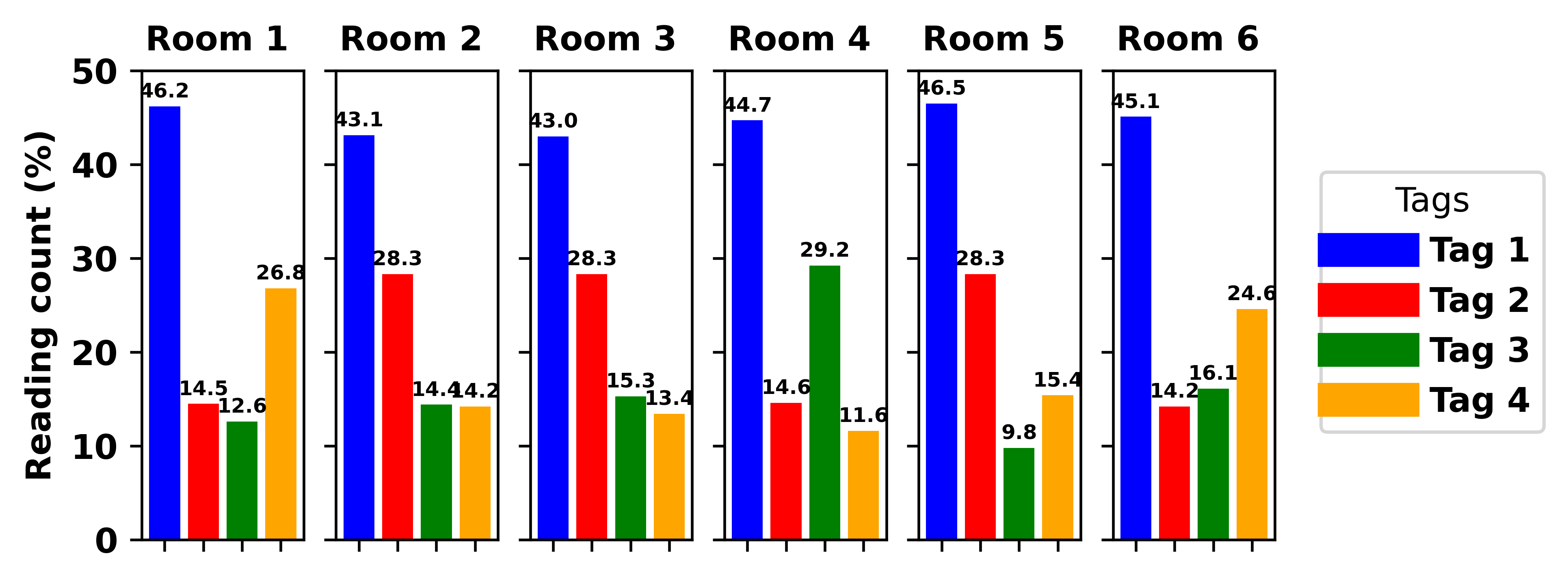}
    \caption{(a) Distribution of students (left) and samples (right) across the clients \cite{kaggleVGGFace2}
    \\ (b) The percentage of non-IID RSSITag dataset tested with $6$ Jetson Nano}
    \label{fig:7room_tag}
\end{figure}

\textbf{Non-IID dataset distribution}: As depicted in Fig. \ref{fig:7room_tag}a, the configuration of the VGG-Face2 dataset adopts a two-stage partitioning approach to emulate a non-IID distribution on six distinct client nodes, aligned with FL-based combined face and tag tasks at attendance check in the real world. In the first stage, identity classes are randomly assigned to each client within controlled boundaries to promote balanced representation. The second stage subsequently redistributes the residual classes to ensure complete identity inclusion. This results in clients being assigned between 7 and 15 unique identities and receiving sample sizes ranging from 2,293 to 5,067. In particular, RTX 4070 accompanies the largest data share at $22.4\%$, whereas Orin2 holds the least at $10.4\%$ (see Fig. \ref{fig:7room_tag}a). Furthermore, of the RSSITag dataset (see Fig. \ref{fig:7room_tag}b), the data are stochastically divided into 62 spatial zones, with each room receiving a randomly distributed subset of tags, thus intensifying the non-IID nature of the dataset.

\begin{figure}[htbp]
    \centering
    \includegraphics[width=1.0\textwidth]{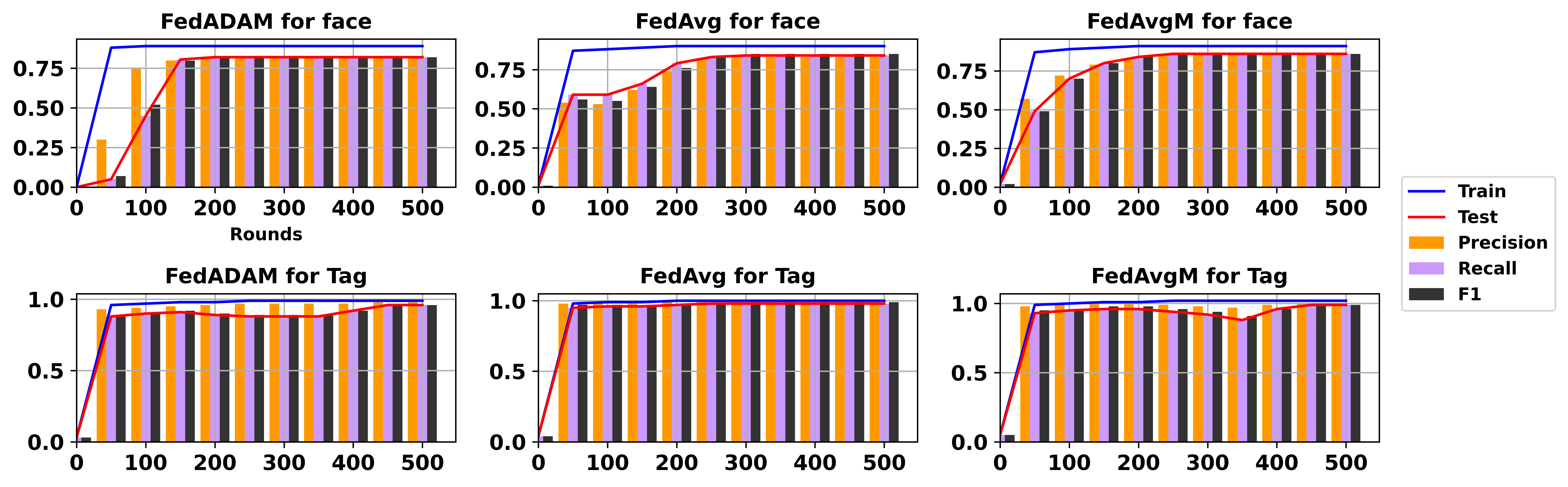}
    \par\vspace{0.5cm}
    \includegraphics[width=1.0\linewidth]{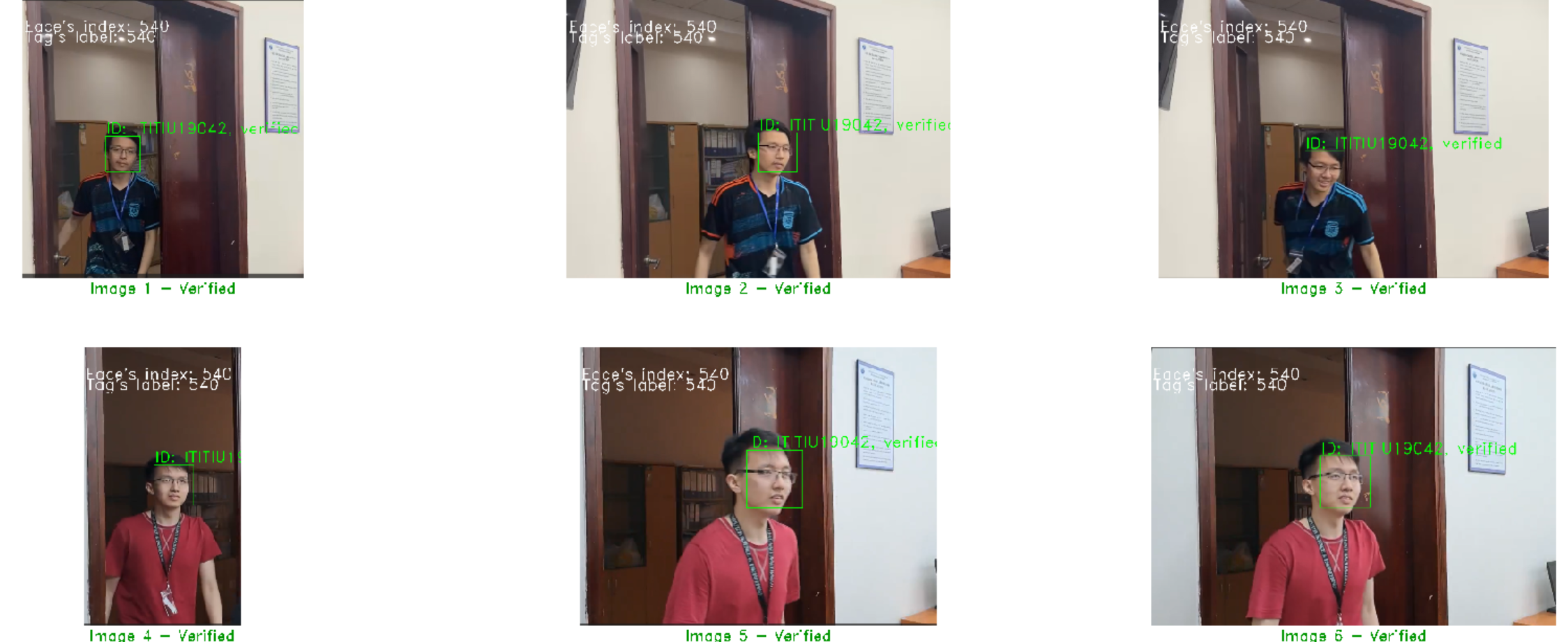}
    \includegraphics[width=1.0\linewidth]{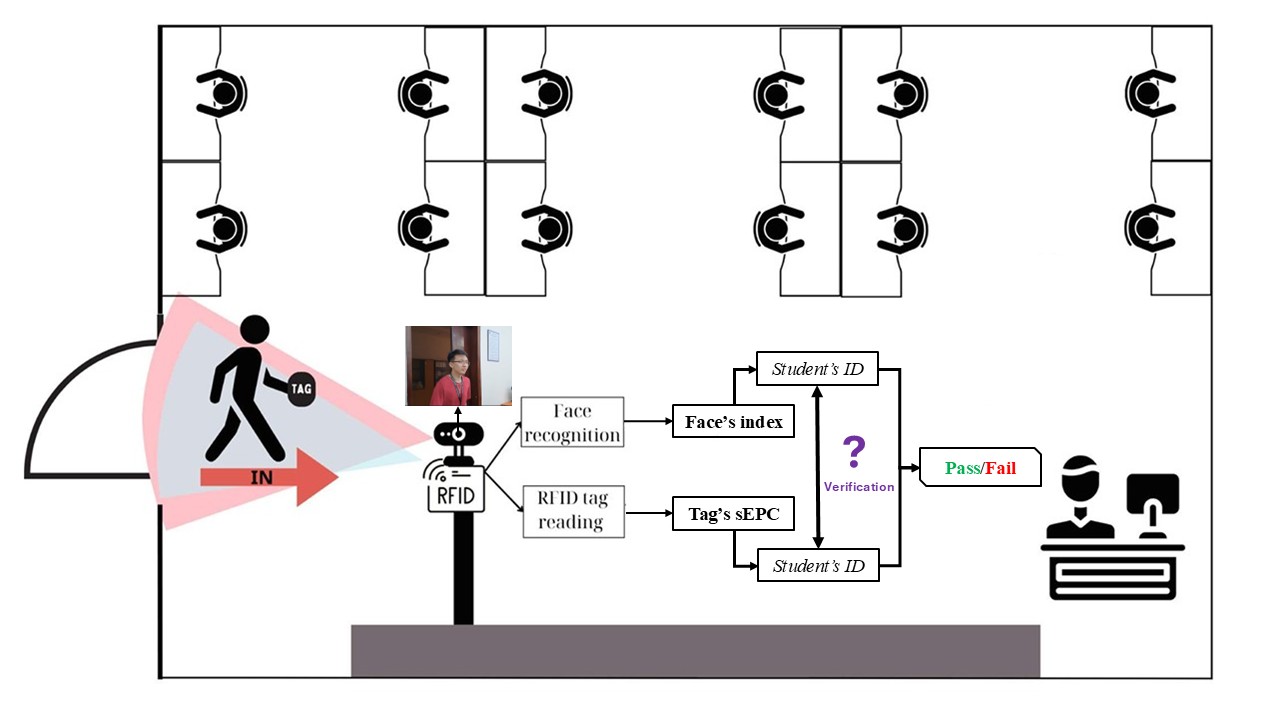}
   \caption{(a) Performance metrics of FedAdam, FedAvg, and FedAvgM for face recognition and group tag classification and (b) Attendance Process using Camera \& UHF-RFID}
    \label{fig:performance_s1}
    \centering
\end{figure}

\textbf{Performance}: Fig. \ref{fig:performance_s1}a presents the comparative performance of multiple federated learning algorithms, where all approaches achieve near-identical test accuracies in their respective optimal rounds, with only marginal discrepancies. FedAdam reaches its peak performance in round $500$, recording a test accuracy of $0.8361$, along with a precision of $0.8350$, a recall of $0.8361$ and an F1 score of $0.8354$. Meanwhile, FedAvg slightly surpasses this result in round $350$, achieving an accuracy of 0.8368, with similar values across all other metrics. FedAvgM exhibits stable, yet slightly lower performance, peaking around round $350$ and $500$ with accuracies marginally below $0.8359$. 
A markedly different trend is observed in the face recognition task depicted in Fig. \ref{fig:performance_s1}a, where FedAvg significantly outperforms the others, achieving a test precision of $0.9396$ in round $500$, accompanied by well-balanced precision, recall, and F1 scores. FedAdam, despite strong early results, exhibits considerable performance fluctuations beyond round $250$, which undermines its ability to generalize effectively. FedAvgM also experiences intermittent instability, although it remains relatively competitive. Taken together, FedAvg emerges as the most robust and reliable method due to its high generalization capacity, superior accuracy, and consistent performance. These results are based on our optimization strategies and the adherence to the non-IID data handling principles. 
Finally, Fig. \ref{fig:performance_s1}b illustrates the practical implementation of the global model trained in a real-world setting at our university. The figure exemplifies an attendance monitoring system in which the student's facial features are identified by a camera, while their identity is concurrently confirmed through a UHF-RFID tag attached to their lanyard.

\subsection{Scenario $2$: Student's Emotional Behavior Tracking Based on FER and Tag Tasks} 
\label{sec:scenario2}

\begin{figure}[htbp]
    \centering
    \includegraphics[width=0.8\linewidth]{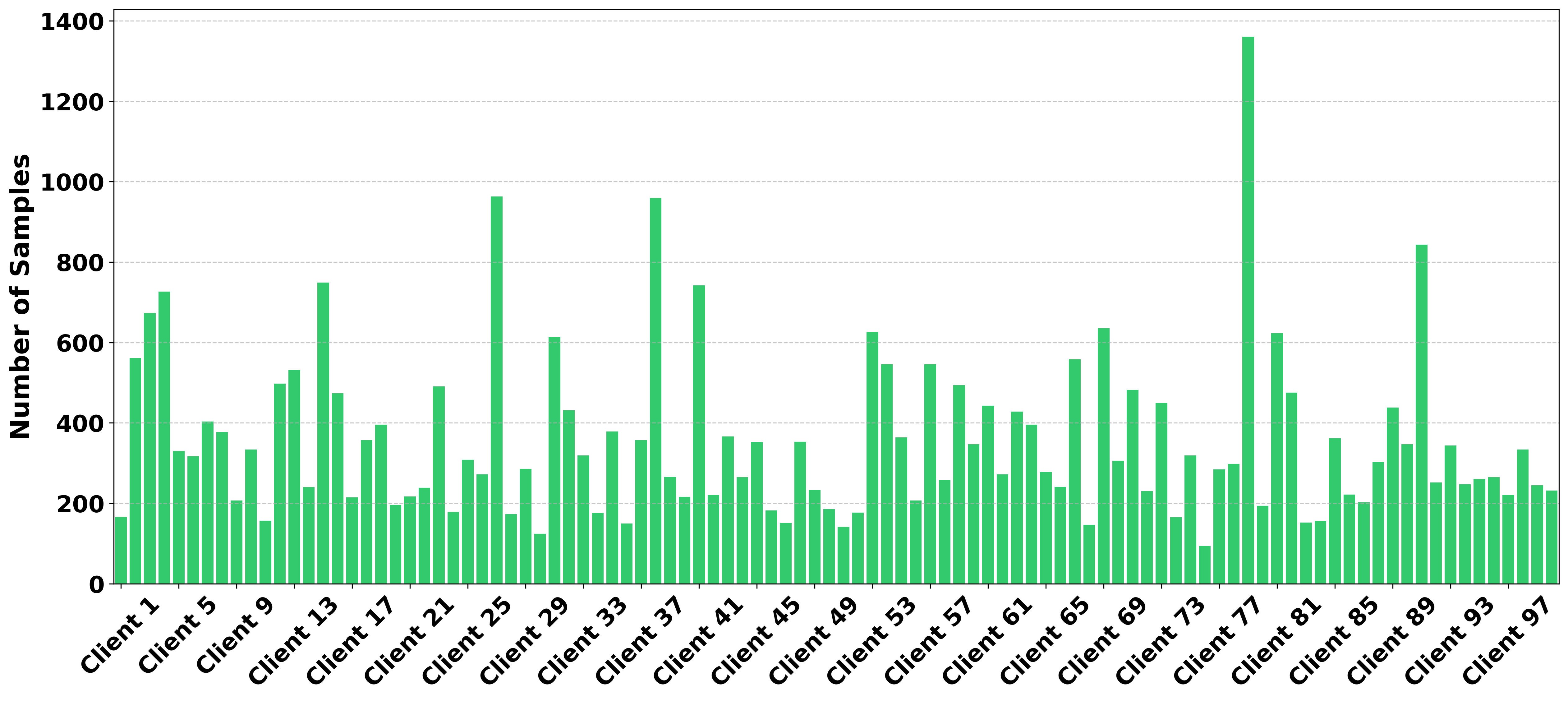}
    \par\vspace{0.25cm}
    \includegraphics[width=1.0\textwidth]{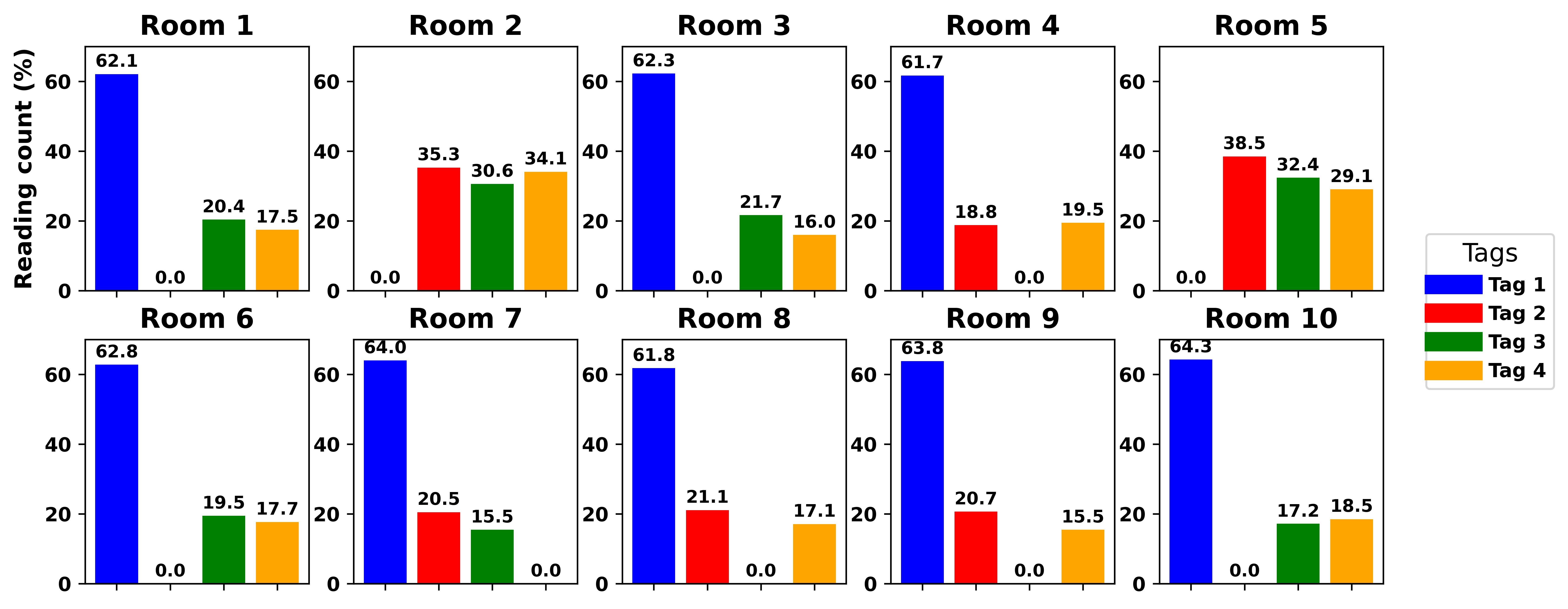}
    \caption{(a) Client sample distribution in FERPlus dataset \cite{barsoum2016training} and (b) proposal RSSITag dataset tested $10$ Jetson Nano}
    \label{fig:FER}
\end{figure}

\textbf{Non-IID dataset distribution}: The percentages of non-IID FERPlus's subsets and RSSITag are shown in Fig. \ref{fig:FER}a and Fig. \ref{fig:FER}b, respectively. The FERPlus data set was partitioned into $100$ clients that received an imbalanced subset of facial expression images, some dominated by a single emotion class and others having a diverse but uneven distribution (see Fig. \ref{fig:FER}a). The RSSITag data set was divided into $103$ rooms, with a random distribution of tags in each room (see Fig. \ref{fig:FER}b). These results are again according to the optimization and the criteria for non-IID data.

\begin{figure}[htbp]
    \centering
    \includegraphics[width=1.0\linewidth]{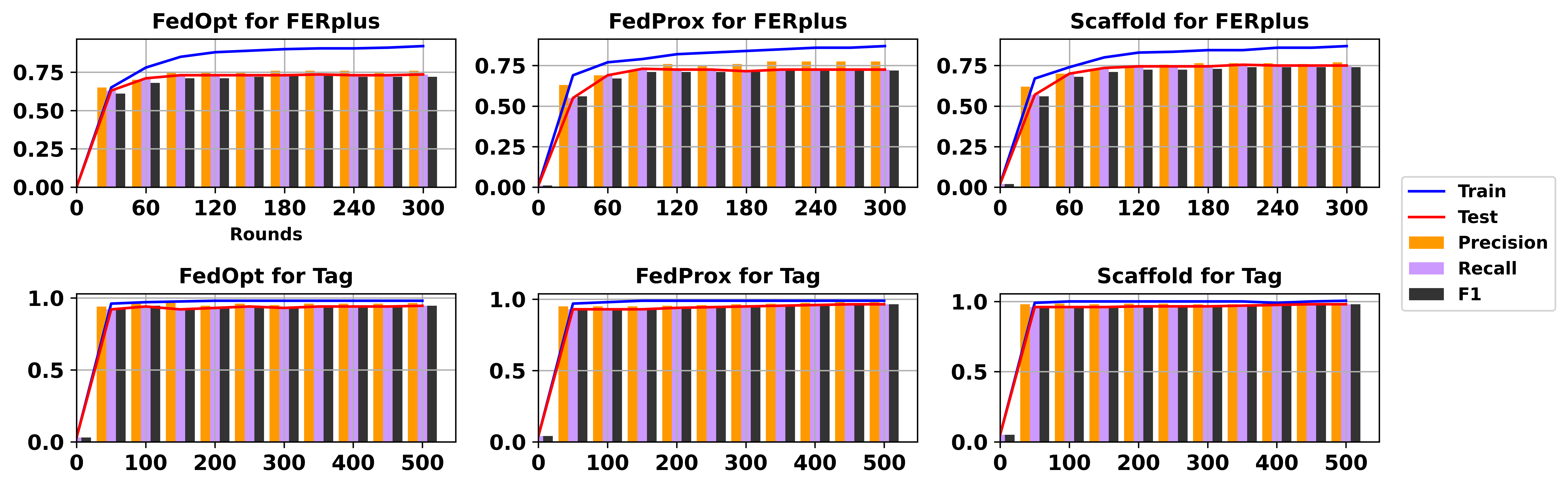}
    \par\vspace{0.25cm}
    \includegraphics[width=1.0\linewidth]{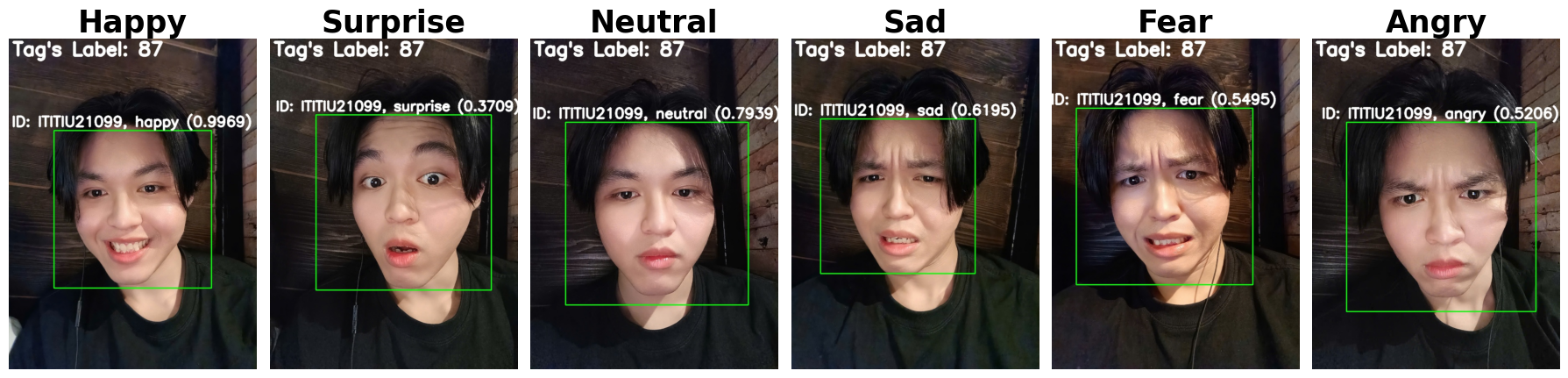}
    \caption{(a) Performance metrics of FedOpt, FedProx, and SCAFFOLD for FER and group tag classification in Fig. \ref{fig:FER} and
    (b) Students' Emotional Behavior Tracking}
    \label{fig:performance_s2}
\end{figure}

\textbf{Performance}: In our FER experiments, each method shows its own strengths in their optimal rounds. In Fig. \ref{fig:performance_s2}a), The performance of test accuracy, precision, and FedOpt F1 score is $0.7487$, $0.7710$, and $0.7408$ around $300$, respectively. FedProx achieves its best performance in the round $200$, recording a test accuracy of $0.7444$ with slightly lower precision and F$1$ values. Meanwhile, SCAFFOLD performs best in round $250$, achieving the highest test accuracy of $0.7617$, along with a precision of $0.7912$ and an F1-score of $0.7558$. In general, SCAFFOLD shows superior generalization compared to the other two methods in the context of facial emotion recognition.
The results of the RSSITag dataset (see Fig. \ref{fig:performance_s2}b) show promising performance across three federated learning methods. For example, FedOpt improves from a modest test accuracy of $0.9365$ in round $500$, demonstrating strong convergence over time. In addition, FedProx starts with a higher baseline ($0.8146$) and reaches the highest test accuracy of $0.9480$ in round $500$, along with a well-balanced precision, recall and F1 score. In addition, SCAFFOLD similarly achieves competitive performance, culminating in $0.9369$ test accuracy at round $500$. Overall, these findings highlight the effective generalization of federated learning approaches in the RSSITag dataset, with FedProx slightly outperforming the others in final test accuracy and metric balance. We tested across various expressions shown in Fig. \ref{fig:performance_s2}b. The results include the tag label, which represents the student's tag ID, then his emotion, and the corresponding confidence varying from $0.3709$ (surprise) to $0.9969$ (happy).

\section{Conclusion}
In conclusion, FedSAP has an architecture that slightly improves the generalization, convergence, and efficiency of the model. It does this by introducing optimized training strategies for both the server and client sides, setting general criteria for non-IID data partitioning, and allowing multitasking processes to handle multiple workloads efficiently in edge environments. The efficiency of the framework lies particularly in its ability to conduct two-phase evaluations, where the simulation phase utilizes unique FL optimization strategies to achieve a slight accuracy improvement compared to the traditional FL framework. In the real-world phase, we tested our implementation on various datasets across multiple heterogeneous computing platforms. Our framework incorporates updated weights instead of relying on traditional gradient updates, enabling faster convergence and reducing communication overhead between the server and clients. Direct weight updates, on the other hand, make the training process more unstable. To mitigate this, we added an adaptive learning rate mechanism to keep it from changing too much. For future development, we are aiming to solve more computer vision modalities and add more optimizations to further stabilize the client's local weight updates.

\subsubsection{Acknowledgements:} This research is funded by Vietnam National University Ho Chi Minh City (VNU-HCM) under grant number B2024-28-08. This research is also supported by the central Interdisciplinary Laboratory in Electronics and Information Technology "AI and Cooperation Robot", International University - Vietnam National University of Ho Chi Minh City.

%
%
%
\bibliographystyle{splncs04}
\bibliography{references}
\end{document}